\documentclass[10pt,twocolumn,letterpaper]{article}
\usepackage[letterpaper,top=0.63in,bottom=0.78in,left=0.72in,right=0.72in]{geometry}
\usepackage[T1]{fontenc}
\usepackage{fix-cm}
\usepackage{times}
\usepackage[numbers]{natbib}
\usepackage{amsmath,amssymb,graphicx,booktabs,multirow}
\usepackage[table]{xcolor}
\usepackage{titlesec}
\usepackage[font=small,labelfont=bf,labelsep=period]{caption}
\usepackage{wrp-title} % optional flags: nologos, white, fullnames
\usepackage[bookmarks=true,hidelinks]{hyperref}
\newcommand{\WRPNames}{%
  \WRPLine{%
    \WRPName{Nan Sun}{1,15,16*}\WRPsep%
    \WRPName{Runze Suo}{2,3,15,16*}\WRPsep%
    \WRPName{Yongkun Yang}{1*}\WRPsep%
    \WRPName{Lishan Yang}{4*}\WRPsep%
    \WRPName{Wenxuan Song}{5*},}%
  \WRPLine{%
    \WRPName{Qinlei Xie}{1}\WRPsep%
    \WRPName{Ryan Ruihan Gao}{6}\WRPsep%
    \WRPName{Yujia Zeng}{7}\WRPsep%
    \WRPName{Qiwei Li}{8,15,16}\WRPsep%
    \WRPName{Kangchen Lv}{1,15,16}\WRPsep%
    \WRPName{Jiaxi Song}{1,15,16},}%
  \WRPLine{%
    \WRPName{Jun Guo}{1,15,16}\WRPsep%
    \WRPName{Long Qian}{9,15,16}\WRPsep%
    \WRPName{Wen Ye}{10,15,16}\WRPsep%
    \WRPName{Mengzhen Liu}{8,15,16}\WRPsep%
    \WRPName{Zhengshen Zhang}{14,15,16}\WRPsep%
    \WRPName{Xiaoshen Han}{11,15,16},}%
  \WRPLine{%
    \WRPName{Jiahang Cao}{11,15,16}\WRPsep%
    \WRPName{Hengkai Tan}{1}\WRPsep%
    \WRPName{Qize Yu}{8}\WRPsep%
    \WRPName{Hang Lai}{15,16}\WRPsep%
    \WRPName{Heyun Wang}{15,16}\WRPsep%
    \WRPName{Jihong Zhu}{12},}%
  \WRPLine{%
    \WRPName{Xuanhan Wang}{13}\WRPsep%
    \WRPName{Xinghang Li}{15,16\textdagger\textdaggerdbl}\WRPsep%
    \WRPName{Tao Kong}{15,16\textdaggerdbl}\WRPsep%
    \WRPName{Jingkuan Song}{2,13\textdaggerdbl}\WRPsep%
    \WRPName{David Hsu}{14\textdaggerdbl}\WRPsep%
    \WRPName{Huaping Liu}{1\textdaggerdbl}}%
}
\newcommand{\WRPInstitutions}{%
  \WRPInst{1}{THU}\enspace
  \WRPInst{2}{SII}\enspace
  \WRPInst{3}{Fudan}\enspace
  \WRPInst{4}{U. of Adelaide}\enspace
  \WRPInst{5}{HKUST(GZ)}\enspace
  \WRPInst{6}{UW}\enspace
  \WRPInst{7}{UC Berkeley}\enspace
  \WRPInst{8}{PKU}\\
  \WRPInst{9}{XJTU}\enspace
  \WRPInst{10}{CASIA}\enspace
  \WRPInst{11}{SJTU}\enspace
  \WRPInst{12}{U. of York}\enspace
  \WRPInst{13}{Tongji}\enspace
  \WRPInst{14}{NUS}\enspace
  \WRPInst{15}{Xiaomi Robotics}\\
  {\fontsize{9.1}{11}\selectfont\WRPInst{16}{Beijing Key Laboratory of Intelligent Driving Foundation Models and Simulation}}%
}
\newcommand{\WRPRoles}{%
  \textsuperscript{*}Equal contribution\qquad
  \textsuperscript{\textdagger}Project lead\qquad
  \textsuperscript{\textdaggerdbl}Corresponding authors}
\newcommand{\WRPFullInstitutions}{%
  \WRPInst{1}{Tsinghua University}\enspace
  \WRPInst{2}{Shanghai Innovation Institute}\enspace
  \WRPInst{3}{Fudan University}\\
  \WRPInst{4}{University of Adelaide}\enspace
  \WRPInst{5}{The Hong Kong University of Science and Technology (Guangzhou)}\\
  \WRPInst{6}{University of Washington}\enspace
  \WRPInst{7}{University of California, Berkeley}\enspace
  \WRPInst{8}{Peking University}\\
  \WRPInst{9}{Xi'an Jiaotong University}\enspace
  \WRPInst{10}{Institute of Automation, Chinese Academy of Sciences}\\
  \WRPInst{11}{Shanghai Jiao Tong University}\enspace
  \WRPInst{12}{University of York}\enspace
  \WRPInst{13}{Tongji University}\\
  \WRPInst{14}{National University of Singapore}\enspace
  \WRPInst{15}{Xiaomi Robotics}\\
  \WRPInst{16}{Beijing Key Laboratory of Intelligent Driving Foundation Models and Simulation}%
}

\titleformat{\section}{\sffamily\bfseries\large}{\thesection}{.5em}{}
\titleformat{\subsection}{\sffamily\bfseries\normalsize}{\thesubsection}{.45em}{}
\titlespacing*{\section}{0pt}{10pt plus 2pt minus 1pt}{5pt}
\titlespacing*{\subsection}{0pt}{8pt plus 2pt minus 1pt}{3pt}
\renewenvironment{abstract}{\section*{Abstract}\small\noindent}{\par}
\definecolor{bestblue}{HTML}{4A82C8}    % first place
\definecolor{secondteal}{HTML}{2FA382}  % second place
\definecolor{tealtext}{HTML}{2FA382}    %

\title{World Representation Policy: Predictive World Modeling\\
for Scalable Robot Learning Beyond Visual Reconstruction}
\hypersetup{pdftitle={World Representation Policy: Predictive World Modeling for Scalable Robot Learning Beyond Visual Reconstruction},
pdfauthor={Nan Sun, Runze Suo, Yongkun Yang, Lishan Yang, Wenxuan Song, Qinlei Xie, Ryan Ruihan Gao, Yujia Zeng, Qiwei Li, Jiaxi Song, Kangchen Lv, Jun Guo, Long Qian, Wen Ye, Mengzhen Liu, Zhengshen Zhang, Xiaoshen Han, Jiahang Cao, Hengkai Tan, Qize Yu, Hang Lai, Heyun Wang, Jihong Zhu, Xuanhan Wang, Xinghang Li, Tao Kong, Jingkuan Song, David Hsu, Huaping Liu}}
\begin{document}
\makeWRPtitle

\begin{abstract}
Scaling robot learning requires models that can extract transferable knowledge from diverse sources of interaction experience. Yet, existing predictive world models largely rely on reconstruction-oriented visual representations, potentially allocating modeling capacity to appearance details rather than dynamics relevant to control. We argue that the key to scalable robot learning lies not in reconstructing the visual future, but in learning what aspects of the future matter for action. To this end, we introduce World Representation Policy (WRP), a unified world-action model that learns future dynamics directly in semantic, spatiotemporal, and geometric representation spaces. By shifting future prediction from visual reconstruction to action-relevant representation learning, WRP enables scalable pretraining across heterogeneous interaction data. Notably, pretraining WRP exclusively on 10,000 hours of egocentric videos achieves downstream policy performance comparable to pretraining on 1,000 hours of real-world robot trajectories, while joint pretraining on both sources yields further improvements.
Extensive evaluations demonstrate that WRP achieves competitive performance on LIBERO-Plus and RoboTwin 2.0, alongside superior generalization across diverse real-world manipulation tasks.
Project page: \textcolor{bestblue}{\url{https://nansun5410.github.io/WRP/}}.
\end{abstract}

\section{Introduction}
\label{sec:introduction}

Scaling robot learning requires leveraging diverse sources of interaction experience~\cite{openx2024rtx}. While teleoperated robot demonstrations provide precise action supervision, their collection remains costly~\cite{chi2024umi}. Large-scale egocentric videos offer diverse physical interactions but introduce moving viewpoints and embodiment gaps~\cite{wang2023mimicplay}. World-action models (WAMs), such as LingBot-VA~\cite{li2026lingbotva} and DreamZero~\cite{ye2026dreamzero}, jointly predict future visual states and actions, often in reconstruction-oriented Video-VAE spaces. Yet, prior work on visual navigation shows that task-relevant, domain-invariant input representations can improve transfer without retaining every appearance detail~\cite{ai2023invariance}. This motivates a related question for predictive policy learning: \emph{Which aspects of future observations should a world-action model predict to support transferable robot control?}

Emerging WAMs investigate alternatives to RGB prediction. Flex-$\pi$~\cite{yan2026flexpi} augments RGB prediction with semantic and geometric streams, while ReWAM~\cite{jiang2026rewam} develops action-grounded representations based on DINO features. EgoWAM~\cite{li2026egowam} and OpenWAM~\cite{wang2026openwam} study future prediction and scalable pretraining across interaction data. Recent work~\cite{liu2026visual} further examines predictive targets and their integration. Inspired also by cross-task transfer in Taskonomy~\cite{zamir2018taskonomy}, we ask not only which representations are useful individually, but how their joint prediction affects policy learning.

We introduce \textbf{World Representation Policy (WRP)}, a world-action model that emphasizes the prediction of action-relevant future representations for generalizable robot control. WRP retains a Mixture-of-Transformers (MoT) design with a world-prediction backbone and a DiT action expert. Its distinction lies in directly predicting semantic, spatiotemporal, and geometric features without a future RGB reconstruction target or a separately learned latent bottleneck. Selective cross-stream attention couples these prediction objectives with action learning. Full predictive supervision during pretraining and stream dropout during post-training further separate learning from deployment requirements.

We examine whether this predictive formulation can better utilize heterogeneous human and robot experience, scaling pretraining to 20,000 hours of egocentric videos and 2,300 hours of robot trajectories from public datasets. Rather than treating the combination of data sources as novel in itself, we demonstrate that WRP facilitates human-to-robot transfer and enables synergistic learning from human and robot data. WRP achieves competitive performance on LIBERO-Plus~\cite{fei2026liberoplus} and RoboTwin 2.0~\cite{chen2026robotwin2}, while demonstrating strong generalization across diverse real-world manipulation tasks.

\begin{figure*}[!t]
    \centering
    % TODO: update embedded figure labels to Single/Multiple World Targets (action output excluded).
    \includegraphics[width=1.0\textwidth]{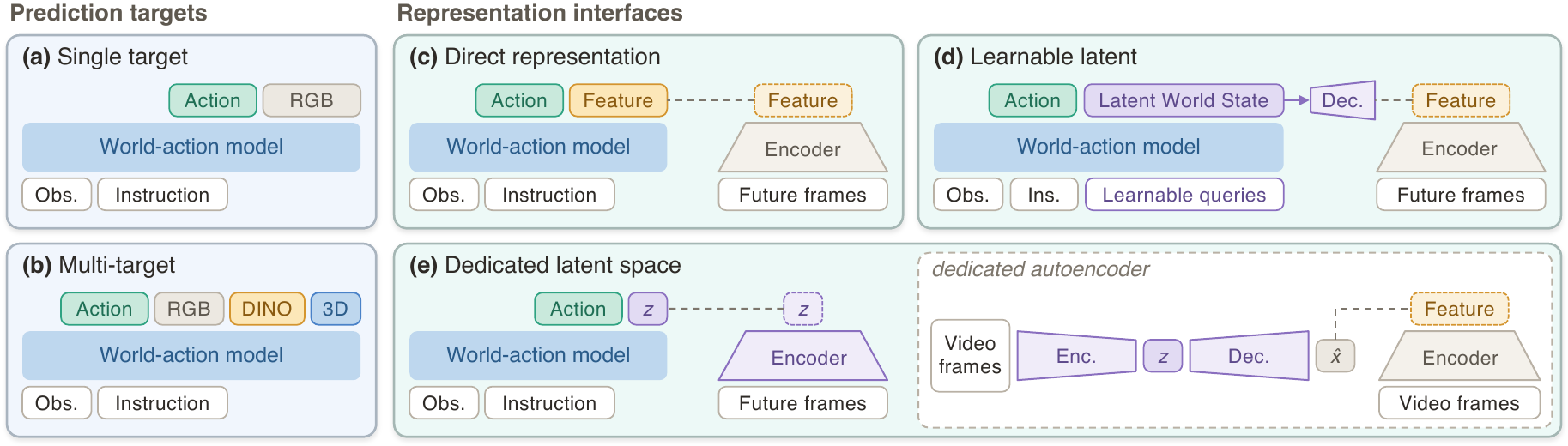}
    
    \caption{\textbf{Future world-prediction paradigms for world-action models.}
    We categorize world-prediction targets and representation interfaces independently of the action output, which is common to these policies.}

    \label{fig:paradigms}

\end{figure*}

Our main contributions are threefold:
\begin{itemize}
    \item \textbf{A Study of Future Prediction Targets for Control.}
    We systematically compare individual and combined visual targets. In Sec.~\ref{sec:representation_ablation}, RGB is the strongest individual target, whereas jointly predicting semantic, spatiotemporal, and geometric features without RGB improves the point estimates by 4.7 and 3.4 points on the two benchmarks.

    \item \textbf{Direct Multi-Representation World-Action Learning.}
    WRP integrates distinct non-RGB prediction streams with an action expert through selective cross-stream attention, enabling transferable predictive knowledge to be learned from heterogeneous human and robot interactions.

    \item \textbf{Generalizable Robot Manipulation.}
    WRP achieves competitive performance on simulation benchmarks and improved generalization across diverse real-world tasks, highlighting the effectiveness of future representation prediction and heterogeneous pretraining.
\end{itemize}

\section{Future World-Prediction Paradigms}
\label{sec:preliminaries}

We characterize world-action models along two dimensions: the targets of future prediction and the interfaces used to organize them (Fig.~\ref{fig:paradigms}). Here, \emph{predictive representation learning} refers to learning model features and dynamics through prediction in predefined or separately learned feature spaces, rather than necessarily learning the target encoders themselves.

\noindent\textbf{World Prediction Targets.}
In the MoT formulation, a world-prediction backbone and an action expert jointly model future observations and actions. Our taxonomy concerns only the former, as action prediction is shared across all settings.
\begin{itemize}
    \item \textbf{Single world-representation target.}
    Defines future world prediction through a single representation, including (1) \emph{reconstruction-oriented visual latents} (Wan Video-VAE~\cite{wan2025}), (2) \emph{semantic features} (DINOv3~\cite{simeoni2025dinov3}), (3) \emph{spatiotemporal features} (V-JEPA 2.1~\cite{murlabadia2026vjepa21}), or (4) \emph{3D geometric representations} (Pointmaps~\cite{wang2024dust3r}).

    \item \textbf{Multiple world-representation targets.}
    Characterizes the future world through multiple representations, either in separate prediction streams, as in Flex-$\pi$~\cite{yan2026flexpi}, or through a unified latent space trained with multiple objectives, as in GE-Act 2.0~\cite{liu2026geact20pretrainingscaling}.
\end{itemize}

\noindent\textbf{Representation Interfaces.}
The second dimension concerns how the prediction space is defined:
\begin{itemize}
    \item \textbf{Direct representation prediction.}
    Directly adopts existing pretrained representations or established geometric formulations as prediction targets.
    
    \item \textbf{Learnable latent prediction.}
    Introduces learnable queries or latent bottlenecks jointly optimized with the world model, as in EgoWAM~\cite{li2026egowam} and ReWAM~\cite{jiang2026rewam}.
    
    \item \textbf{Dedicated latent-space prediction.}
    Constructs a new latent space tailored to robotic control using pretrained representations as supervisory signals, as in the control-oriented autoencoder of GE-Act 2.0~\cite{liu2026geact20pretrainingscaling}.
\end{itemize}

These two dimensions characterize what to predict and how to organize predictive information, respectively. Our empirical findings in Sec.~\ref{sec:experiments} guide the design of WRP.

\begin{figure*}[t]
    \centering
    \includegraphics[width=\textwidth]{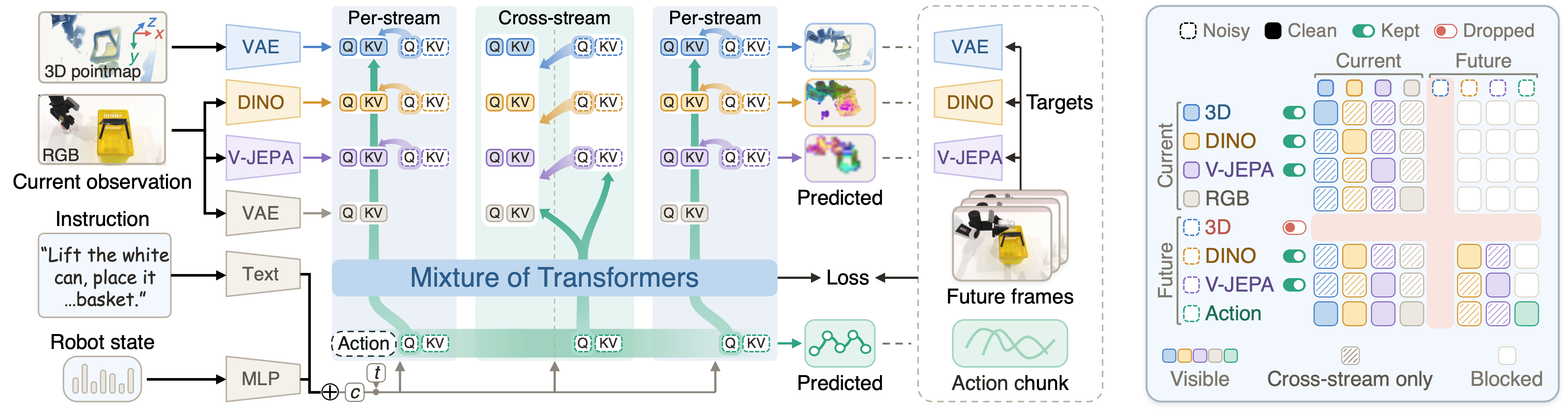}

    \caption{\textbf{Overview of World Representation Policy.}
    WRP jointly predicts future semantic, spatiotemporal, and 3D geometric features with a Wan-based world backbone and robot actions with a DiT action expert.
    Selective cross-stream attention enables information exchange while preserving representation-specific inductive biases.
    Stream dropout during post-training enables flexible action generation under varying computational budgets.}
    \label{fig:method}

\end{figure*}

\section{World Representation Policy}
\label{sec:wrp}

WRP is a world-action model that uses direct multi-representation prediction to support robot control. We retain joint world and action modeling while replacing future RGB prediction with distinct non-RGB feature objectives. The design combines selective cross-stream attention, full representation supervision during pretraining, and flexible stream selection during post-training.

\subsection{Multi-Representation World-Action Learning}
\label{sec:wrp_representation}
\label{sec:wrp_objective}

As illustrated in Fig.~\ref{fig:method}, WRP follows a MoT architecture comprising a pretrained Wan2.2-TI2V-5B world-prediction backbone~\cite{wan2025} and a DiT action expert. The world streams predict DINO features, V-JEPA features, and 3D pointmaps, while the action expert predicts robot actions. WRP removes the future RGB prediction objective while retaining current RGB tokens encoded by the pretrained Video-VAE as visual conditioning anchors. Following Flex-$\pi$~\cite{yan2026flexpi}, we also encode 3D pointmaps using the Video-VAE. WRP directly predicts each representation in its respective feature space without introducing a learned aggregation bottleneck.

Given the current observation $o_t$, language instruction $l$, and proprioceptive state $s_t$, WRP conditions on current visual tokens and a concatenated language-state sequence. All streams access the language-state sequence through cross-attention. For each future representation $m\in\mathcal{M}$, a target encoder provides supervision:
\begin{equation}
    z_{t+\Delta}^{m}=E_m(o_{t+\Delta}),
    \quad m\in\mathcal{M}.\end{equation}
Modality-specific projections align feature dimensions with the shared backbone.

WRP couples world prediction and action generation through layer-selective cross-stream attention. In early and late layers, visual streams attend within their respective modalities, while action tokens attend to all current observations and themselves. Intermediate layers additionally enable cross-modal visual attention and allow action tokens to attend to future representations. Current tokens cannot attend to future tokens, and visual tokens cannot attend to actions. During post-training, stream dropout selectively removes future representation streams while retaining all current tokens and the action expert.

We jointly optimize world prediction and action generation using a unified flow-matching objective:
\begin{equation}
\begin{aligned}
\mathcal{L}_{\mathrm{WRP}}
&=\mathbb{E}_{x,\mathcal{S},\tau,\epsilon}
\left[\sum_{k\in\mathcal{S}}\lambda_k q_k(x)\ell_k\right],\\
\ell_k
&=\left\|v_\theta^k(\mathbf{y}_\tau^{\mathcal{S}},c,\tau)
-u_\tau^k\right\|_2^2.
\end{aligned}
\label{eq:wrp_loss}
\end{equation}
Here, $\mathcal{S}=\mathcal{M}_{\mathrm{act}}\cup\{a\}$ comprises the active future representation streams $\mathcal{M}_{\mathrm{act}}\subseteq\mathcal{M}$ and the always-active action expert $a$. All representation streams remain active during pretraining. $\mathbf{y}_\tau^{\mathcal{S}}=\{y_\tau^k\}_{k\in\mathcal{S}}$ denotes the noisy inputs subject to the attention mask, and $c$ denotes the conditioning information. For each stream $k$, $u_\tau^k$ is the target velocity, $\lambda_k$ its loss weight, and $q_k(x)$ indicates supervision availability. $\tau$ and $\epsilon$ denote the flow timestep and sampled noise, respectively.

\subsection{Scalable Pretraining and Flexible Post-Training}
\label{sec:wrp_scaling}
\label{sec:wrp_posttraining}

\noindent\textbf{Heterogeneous Experience.}
We leverage large-scale egocentric human videos and teleoperated robot trajectories for world-action pretraining. To facilitate consistent representation learning across human and robot experience, we transform egocentric videos into fixed-view observations through depth and camera pose estimation, geometric reprojection, and inpainting of disoccluded regions. Human hand trajectories are represented as relative end-effector poses. 

% Under the same downstream evaluation protocol, pretraining on 10,000 hours of egocentric videos from Lightwheel's EgoStandard~\cite{lightwheel2026egosuite} achieves performance comparable to pretraining on 1,000 hours of robot trajectories from AgiBot World~\cite{bu2025agibot}, demonstrating the transferability of predictive knowledge from human interactions.

\noindent\textbf{Full-Representation Pretraining.}
We jointly pretrain WRP on approximately 20,000 hours of egocentric videos from VITRA~\cite{li2025vitra}, Xperience~\cite{ropedia2026xperience}, EgoVerse~\cite{punamiya2026egoverse}, EgoDex~\cite{hoque2025egodex}, EgoLive~\cite{li2026egolive}, EgoPro, and EgoStandard~\cite{lightwheel2026egosuite}, together with 2,300 hours of real-world robot trajectories from AgiBot World~\cite{bu2025agibot} and DROID~\cite{khazatsky2024droid}. We keep all selected future-representation streams active during pretraining, allowing their prediction objectives to jointly shape the world backbone before introducing reduced-stream inference. 

\noindent\textbf{Flexible Post-Training.}
Predicting all future representations incurs substantial inference overhead. We therefore introduce stream dropout during post-training, randomly selecting subsets of future representation streams to adapt the action expert to varying computational budgets. The action expert can generate actions even without any future streams, allowing reduced-stream or action-only inference without requiring all future features to be generated at deployment.

\section{Experiments}
\label{sec:experiments}

We structure our experiments around three questions:
(1) To what extent is future RGB reconstruction necessary for effective world-action learning?
(2) How do semantic, spatiotemporal, and geometric targets contribute to robot control?
(3) How can representation-based pretraining leverage heterogeneous interaction data, particularly large-scale egocentric videos, for better generalization?

\subsection{Experimental Setup}
\label{sec:exp_setup}

\noindent\textbf{Benchmarks.}
Our evaluation covers three simulation benchmarks: (1) \textbf{LIBERO}~\cite{liu2023liberobenchmarkingknowledgetransfer}, which consists of four manipulation suites designed to evaluate knowledge transfer across diverse tasks; (2) \textbf{LIBERO-Plus}~\cite{fei2026liberoplus}, which extends LIBERO with seven types of distribution shifts; and (3) \textbf{RoboTwin 2.0}~\cite{chen2026robotwin2}, which comprises 50 diverse bimanual manipulation tasks with extensive domain randomization.

\noindent\textbf{Baselines.}
We group WAM baselines by their \emph{world-prediction supervision}:
\emph{(1) RGB-oriented prediction}, including LingBot-VA~\cite{li2026lingbotva}, Fast-WAM~\cite{yuan2026fastwam}, OpenWAM~\cite{wang2026openwam}, and HumanWAM~\cite{openhumanwam2026};
\emph{(2) single non-RGB representation}, including EgoWAM~\cite{li2026egowam}, JEPA-WAM~\cite{lin2026jepawam}, and ResWAM~\cite{fan2026reswam};
and \emph{(3) multiple world representations}, including Flex-$\pi$~\cite{yan2026flexpi} and GE-Act 2.0~\cite{liu2026geact20pretrainingscaling}.

\noindent\textbf{Ablations.}
Under a unified backbone, we investigate prediction targets, cross-stream attention, stream dropout, and pretrained initialization. We further study the effects of egocentric data scale, fixed-view reprojection, and ego-robot co-training on downstream policy performance.

\begin{table}[t]
\centering
\caption{\textbf{Ablation of future world-prediction targets.}
We report success rates (\%) as mean $\pm$ standard deviation
over five independent runs.}
\label{tab:representation_ablation}

\setlength{\tabcolsep}{2.5pt}
\renewcommand{\arraystretch}{1.08}
\scriptsize

\begin{tabular}{@{}lcccccc@{}}
\toprule
\textbf{Setting} &
\textbf{RGB} &
\textbf{DINO} &
\textbf{V-JEPA} &
\textbf{3D} &
\shortstack{\textbf{RoboTwin}\\\textbf{C2C}} &
\textbf{LIBERO} \\
\midrule

\multirow{4}{*}{\shortstack[l]{Single world\\target}}
& $\checkmark$ & & &
& \textbf{80.6 $\pm$ 1.4}
& \textbf{92.1 $\pm$ 0.9} \\

& & $\checkmark$ & &
& 76.8 $\pm$ 1.1
& 90.6 $\pm$ 1.0 \\

& & & $\checkmark$ &
& 75.5 $\pm$ 0.8
& 91.5 $\pm$ 1.6 \\

& & & & $\checkmark$
& 75.2 $\pm$ 1.3
& 91.0 $\pm$ 0.8 \\

\midrule

\multirow{4}{*}{\shortstack[l]{Multiple world\\targets, w/o RGB}}
& & $\checkmark$ & $\checkmark$ &
& 80.4 $\pm$ 0.4
& 92.8 $\pm$ 0.9 \\

& & $\checkmark$ & & $\checkmark$
& 81.2 $\pm$ 1.0
& 93.7 $\pm$ 0.4 \\

& & & $\checkmark$ & $\checkmark$
& 78.9 $\pm$ 1.1
& 91.5 $\pm$ 1.4 \\

& & $\checkmark$ & $\checkmark$ & $\checkmark$
& \textbf{\underline{85.3 $\pm$ 0.9}}
& \textbf{\underline{95.5 $\pm$ 0.5}} \\

\midrule

\multirow{7}{*}{\shortstack[l]{Multiple world\\targets, w/ RGB}}
& $\checkmark$ & $\checkmark$ & &
& 77.9 $\pm$ 1.3
& 92.0 $\pm$ 0.8 \\

& $\checkmark$ & & $\checkmark$ &
& 76.4 $\pm$ 1.5
& 91.7 $\pm$ 0.5 \\

& $\checkmark$ & & & $\checkmark$
& 78.2 $\pm$ 0.2
& 92.4 $\pm$ 0.7 \\

& $\checkmark$ & $\checkmark$ & $\checkmark$ &
& 77.9 $\pm$ 1.4
& 92.4 $\pm$ 0.9 \\

& $\checkmark$ & $\checkmark$ & & $\checkmark$
& \textbf{79.3 $\pm$ 0.3}
& \textbf{92.9 $\pm$ 0.8} \\

& $\checkmark$ & & $\checkmark$ & $\checkmark$
& 76.8 $\pm$ 0.9
& 91.9 $\pm$ 1.5 \\

& $\checkmark$ & $\checkmark$ & $\checkmark$ & $\checkmark$
& 75.1 $\pm$ 1.6
& 90.5 $\pm$ 1.0 \\

\bottomrule
\end{tabular}

\end{table}

\subsection{Understanding the Interplay of Predictive Representations}
\label{sec:representation_ablation}

We conduct a controlled study using the multi-stream architecture of Flex-$\pi$~\cite{yan2026flexpi}, initialized from Wan2.2-TI2V-5B~\cite{wan2025}. Beyond its original prediction targets---video VAE latents~\cite{wan2025}, DINOv3 features~\cite{simeoni2025dinov3}, and 3D pointmaps~\cite{wang2024dust3r}---we introduce a V-JEPA 2.1 stream~\cite{murlabadia2026vjepa21}. Table~\ref{tab:representation_ablation} summarizes the results.

\noindent\textbf{Reconstruction-oriented representations provide rich standalone supervision.}
RGB latent prediction outperforms other individual targets, achieving 80.6\% on RoboTwin 2.0 Clean2Clean and 92.1\% on LIBERO. Its advantage may arise from preserving a broader range of visual information than individual abstract representations, although not all appearance details are relevant to control.

\noindent\textbf{Complementary representations capture distinct aspects of future dynamics.}
Jointly predicting DINO, V-JEPA, and 3D pointmaps achieves the highest success rates of 85.3\% and 95.5\%, surpassing RGB-only prediction by 4.7 and 3.4 percentage points. These representations provide complementary inductive biases toward semantic correspondences, interaction dynamics, and spatial configurations, compensating for information discarded by individual representations.

\noindent\textbf{RGB reconstruction exhibits limited synergy with complementary representations.}
Unlike non-RGB combinations, adding prediction targets alongside RGB reconstruction yields no consistent gains. We hypothesize that once semantic, spatiotemporal, and geometric information is explicitly modeled, RGB prediction introduces redundant appearance supervision and potentially competing optimization signals. This highlights the importance of representational complementarity over reconstruction fidelity for action generation.

\begin{table}[t]
\centering
\caption{\textbf{Comparison with representative world-action models
and ablations of WRP.}
RoboTwin follows the clean-only training protocol.
Each WRP ablation modifies one design choice while keeping
the remaining settings unchanged.
Bold indicates the best result within each group, and
underlining denotes the overall best result.}
\label{tab:wrp_results}

\setlength{\tabcolsep}{2.5pt}
\renewcommand{\arraystretch}{1.08}
\scriptsize

\resizebox{\columnwidth}{!}{%
\begin{tabular}{@{}lccccccc@{}}
\toprule

\multirow{2}{*}{\textbf{Method}} &
\multicolumn{4}{c}{\textbf{World Targets}} &
\multicolumn{2}{c}{\textbf{RoboTwin 2.0}} &
\multirow{2}{*}{\shortstack{\textbf{LIBERO}\\\textbf{-Plus}}} \\

\cmidrule(lr){2-5}
\cmidrule(lr){6-7}

& RGB & DINO & V-JEPA & 3D & C2C & C2R & \\
\midrule

\multicolumn{8}{@{}l}{\textit{Reconstruction-oriented}} \\[1pt]

LingBot-VA~\cite{li2026lingbotva}
& $\checkmark$ & & &
& 80.7 & 34.6 & \textbf{69.5} \\

Fast-WAM~\cite{yuan2026fastwam}
& $\checkmark$ & & &
& 77.8 & 1.9 & 51.5 \\

OpenWAM-$\alpha$~\cite{wang2026openwam}
& $\checkmark$ & & &
& 89.4 & 48.7 & 69.2 \\

HumanWAM-vanilla~\cite{openhumanwam2026}
& $\checkmark$ & & &
& \textbf{92.1} & \textbf{68.9} & -- \\

\midrule

\multicolumn{8}{@{}l}{\textit{Single non-RGB representation}} \\[1pt]

JEPA-WAM~\cite{lin2026jepawam}
& & & $\checkmark$ &
& -- & -- & 79.2 \\

ResWAM~\cite{fan2026reswam}
& & $\checkmark$ & &
& -- & -- & \textbf{81.1} \\

EgoWAM (3D)~\cite{li2026egowam}
& & & & $\checkmark$
& \textbf{62.3} & \textbf{26.7} & 71.1 \\

\midrule

\multicolumn{8}{@{}l}{\textit{Multiple world representations}} \\[1pt]

Flex-$\pi$~\cite{yan2026flexpi}
& $\checkmark$ & $\checkmark$ & & $\checkmark$
& -- & -- & \textbf{80.9} \\

GE-Act 2.0~\cite{liu2026geact20pretrainingscaling}
& \multicolumn{4}{c}{CoAE latent$^{*}$}
& \textbf{76.7} & \textbf{60.5} & 80.4 \\

\midrule

\multicolumn{8}{@{}l}{\textit{Data and representation variants}} \\[1pt]

w/o fixed-view reprojection
& & $\checkmark$ & $\checkmark$ & $\checkmark$
& 82.6 & 46.8 & \textbf{78.4} \\

w/ future RGB target
& $\checkmark$ & $\checkmark$ & $\checkmark$ & $\checkmark$
& \textbf{86.8} & \textbf{54.7} & 77.1 \\

Learnable-query aggregation
& \multicolumn{4}{c}{Unified query latent$^{\dagger}$}
& 78.2 & 39.6 & 69.1 \\

\midrule

\multicolumn{8}{@{}l}{\textit{Architectural ablations}} \\[1pt]

Random backbone initialization
& & $\checkmark$ & $\checkmark$ & $\checkmark$
& 72.4 & 22.6 & 64.8 \\

Stream dropout during pretraining
& & $\checkmark$ & $\checkmark$ & $\checkmark$
& 80.3 & 35.8 & 71.6 \\

w/o RGB observation anchor
& & $\checkmark$ & $\checkmark$ & $\checkmark$
& 84.7 & 48.7 & 75.6 \\

No cross-stream attention
& & $\checkmark$ & $\checkmark$ & $\checkmark$
& 88.1 & 59.6 & 79.0 \\

Full-layer cross-stream attention
& & $\checkmark$ & $\checkmark$ & $\checkmark$
& \textbf{90.6} & \textbf{66.5} & \textbf{81.5} \\

\midrule

\rowcolor{gray!12}
\textbf{WRP (Ours)}
& & $\checkmark$ & $\checkmark$ & $\checkmark$
& \underline{\textbf{93.5}}
& \underline{\textbf{74.8}}
& \underline{\textbf{84.2}} \\

\bottomrule

\end{tabular}%
}

\vspace{2pt}
\begin{minipage}{\columnwidth}
\scriptsize
$^{*}$ GE-Act 2.0 predicts future states in a unified latent space, learned through RGB reconstruction and
multi-teacher feature alignment with SigLIP, V-JEPA,
and DINO. 

$^{\dagger}$ DINO, V-JEPA, and 3D future representations are
aggregated by learnable query tokens into a unified predictive
latent, rather than being directly predicted in separate streams.
\end{minipage}

\end{table}

\begin{figure*}[t]
    \centering
    \includegraphics[width=\textwidth]{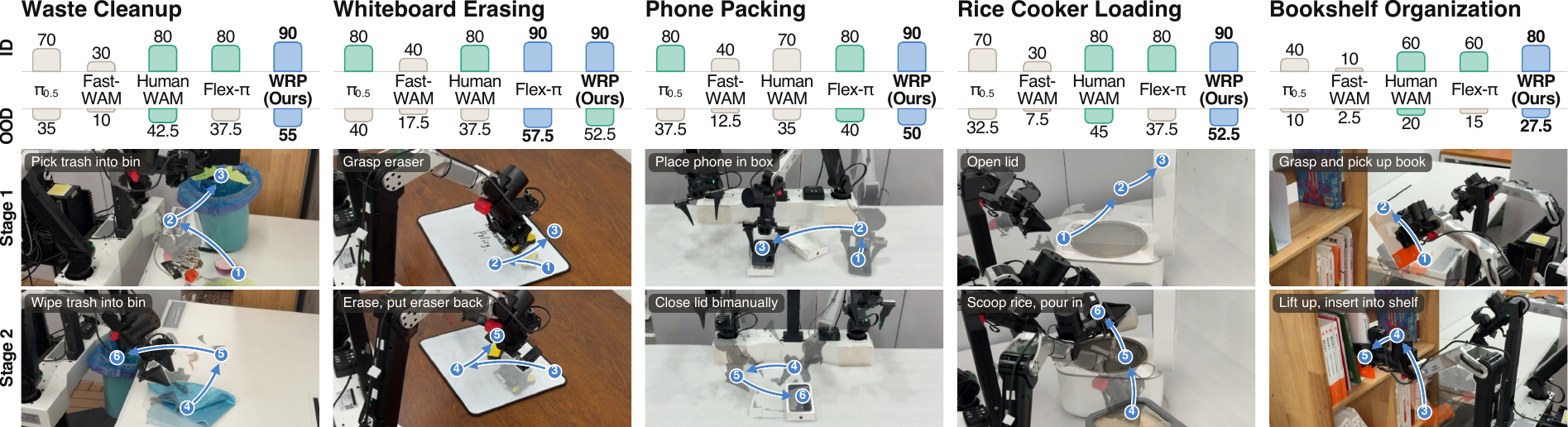}

    \caption{
    % \textbf{Real-world results and task description in five tasks.} dark blue = best, teal = second best.. sequence in the picture represents the execution steps for tasks.
    \textbf{Real-world results and task overview.}
    Bars: success rates (\%); \textcolor{bestblue}{\textbf{blue}} = best, \textcolor{tealtext}{\textbf{teal}} = second best. 
    Images: two stages per task; semi-transparent overlays show earlier states, the solid scene shows the final state, and numbers indicate the execution order.
    }
    \label{fig:realworld}
    
\end{figure*}

\subsection{Exploring the Design Choices of WRP}
\label{sec:wrp_evaluation}

Table~\ref{tab:wrp_results} evaluates WRP, a Wan2.2-TI2V-5B-initialized model pretrained on 20K hours of fixed-view egocentric videos and 2.3K hours of robot trajectories, which directly predicts future semantic, spatiotemporal, and 3D representations.

\noindent\textbf{Direct multi-target prediction enables effective future modeling.}
WRP achieves 93.5\% C2C and 74.8\% C2R, outperforming HumanWAM (92.1\% and 68.9\%) and GE-Act 2.0 (76.7\% and 60.5\%). Adding future RGB prediction or aggregating representations into learnable queries reduces performance to 86.8\%/54.7\% and 78.2\%/39.6\%, respectively. This supports direct prediction of distinct future representations over pixel reconstruction or unified-latent aggregation.

\noindent\textbf{WRP effectively leverages large-scale egocentric experience.}
Despite using fewer egocentric video hours than HumanWAM (20K vs.\ 50K), WRP achieves gains of 1.4 and 5.9 percentage points on C2C and C2R. This demonstrates the effectiveness of WRP's representation-learning architecture in extracting action-relevant knowledge from human interaction.

\noindent\textbf{Structured interaction benefits representation learning.}
Selective cross-stream attention outperforms both isolated streams and full-layer interaction, reaching 93.5\%/74.8\% on C2C/C2R. Removing the RGB observation anchor or applying stream dropout during pretraining also degrades performance. These results highlight the importance of preserving pretrained visual priors, jointly supervising all streams, and enabling selective information exchange.

\subsection{Scaling Heterogeneous Interaction Data}
\label{sec:data_scaling}

\begin{figure}
    \centering
    \includegraphics[width=1.0\linewidth]{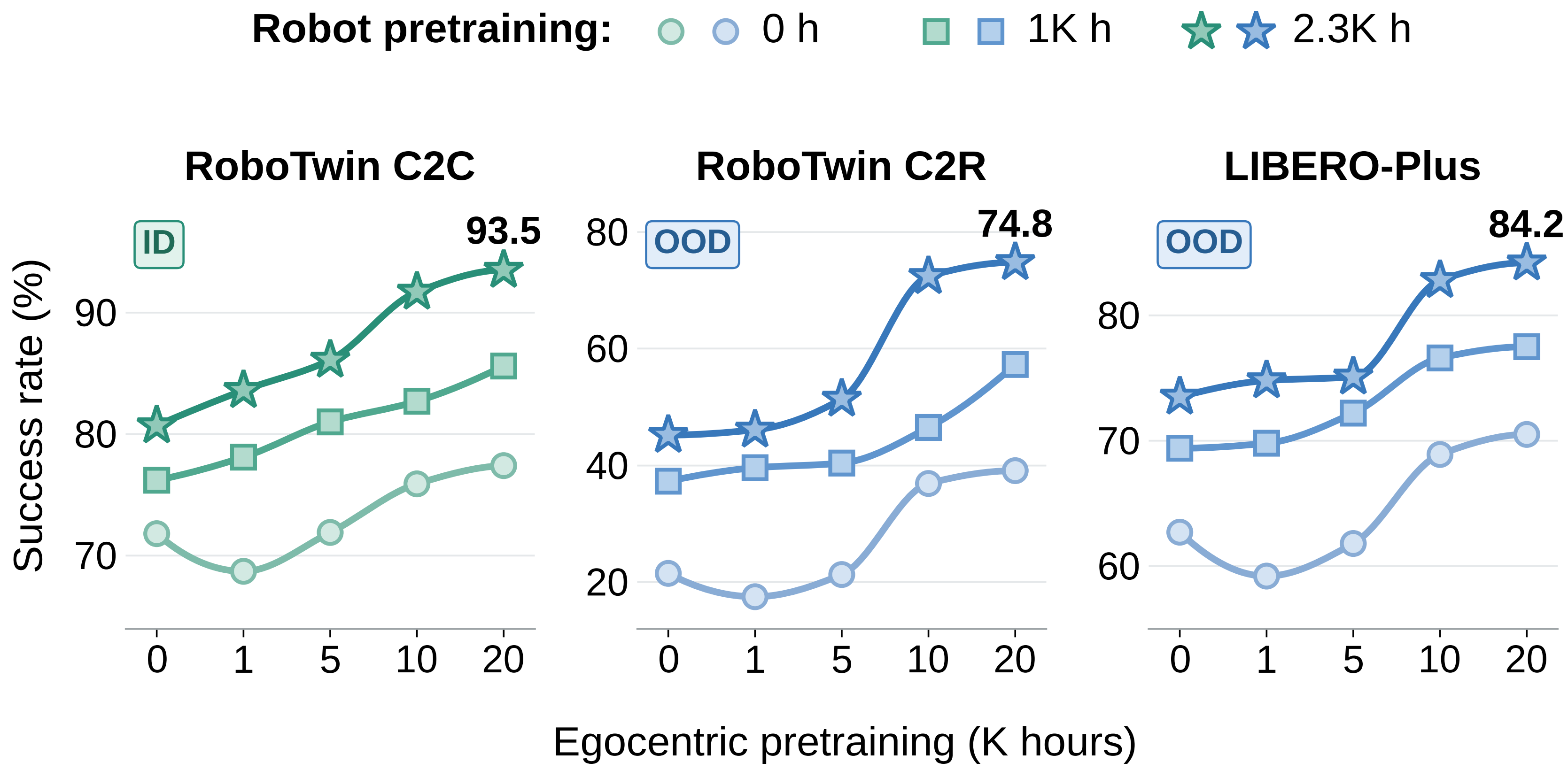}
    \caption{\textbf{Scaling egocentric and robot pretraining data.}
    Despite an initial performance drop at 1K hours, scaling egocentric 
    data consistently improves policy performance, both alone and 
    in combination with robot data.}
    \label{fig:data_scaling}

\end{figure}

Robot data collection is costly, motivating pretraining from abundant egocentric videos. Figure~\ref{fig:data_scaling} outlines comparisons across human and robot data scales.

\noindent\textbf{WRP extracts transferable knowledge from egocentric videos.}
Notably, 10K hours of egocentric videos alone achieve 75.9\% C2C, 36.9\% C2R, and 68.9\% on LIBERO-Plus, closely matching robot-only pretraining with 1K hours. This highlights the potential of WRP to leverage large-scale human interaction experience as a scalable alternative to costly robot collection.

\noindent\textbf{Heterogeneous pretraining enhances generalization.}
Combining 10K hours of egocentric videos with 2.3K hours of robot trajectories improves performance to 91.7\% C2C, 72.4\% C2R, and 82.8\% on LIBERO-Plus, substantially outperforming either data source alone. The 35.5-point C2R gain over ego-only pretraining highlights the importance of integrating human experience with embodiment-specific supervision.

\noindent\textbf{Scaling egocentric data consistently improves performance.}
With robot data fixed at 2.3K hours, increasing egocentric pretraining from 5K to 20K hours steadily improves performance. Notably, doubling egocentric data from 10K to 20K hours brings further gains across all three reported metrics, demonstrating the continued benefits of scaling egocentric experience for world-action learning.

% \begin{table}[t]
% \centering
% \caption{\textbf{Scaling egocentric and robot pretraining data.}
% Within each benchmark, columns correspond to 0, 1K, and 2.3K
% hours of robot pretraining, respectively.}
% \label{tab:data_scaling}

% \setlength{\tabcolsep}{2.2pt}
% \renewcommand{\arraystretch}{1.08}
% \scriptsize

% \begin{tabular}{@{}c*{9}{c}@{}}
% \toprule
% \multirow{3}{*}{\textbf{Ego (h)}} &
% \multicolumn{6}{c}{\textbf{RoboTwin 2.0}} &
% \multicolumn{3}{c}{\textbf{LIBERO-Plus}} \\

% \cmidrule(lr){2-7}
% \cmidrule(lr){8-10}

% & \multicolumn{3}{c}{\textbf{C2C}} &
%   \multicolumn{3}{c}{\textbf{C2R}} &
%   \multicolumn{3}{c}{\textbf{Success}} \\

% \cmidrule(lr){2-4}
% \cmidrule(lr){5-7}
% \cmidrule(lr){8-10}

% & 0 & 1K & 2.3K
% & 0 & 1K & 2.3K
% & 0 & 1K & 2.3K \\

% \midrule

% 0
% & 71.8 & 76.2 & 80.6
% & 21.6 & 37.4 & 45.2
% & 62.7 & 69.3 & 73.5 \\

% 1K
% & 68.7 & 73.4 & 78.6
% & 17.4 & 31.2 & 42.5
% & 59.2 & 66.1 & 71.5 \\

% 5K
% & 70.1 & 75.1 & 82.1
% & 19.3 & 35.6 & 49.8
% & 61.0 & 68.0 & 74.0 \\

% 10K
% & 75.9 & 82.3 & 91.7
% & 36.9 & 51.4 & 72.4
% & 68.9 & 74.6 & 82.8 \\

% 20K
% & 77.4 & 85.6 & \textbf{93.5}
% & 39.2 & 57.3 & \textbf{74.8}
% & 70.5 & 77.5 & \textbf{84.2} \\

% \bottomrule
% \end{tabular}

% \vspace{-4mm}

% \end{table}

% \vspace{-5mm}

\subsection{Real-World Evaluation}
\label{sec:real_world}

\noindent\textbf{Experimental Setup.}
We evaluate WRP on five real-world manipulation tasks:
(1) \textbf{Waste Cleanup},
(2) \textbf{Whiteboard Erasing},
(3) \textbf{Phone Packing},
(4) \textbf{Rice Cooker Loading}, and
(5) \textbf{Bookshelf Organization}.
Experiments are conducted on ARX AC One and LIFT-2S robots, with inference performed on an NVIDIA RTX 5090 GPU.
We consider one in-domain (ID) condition, \textit{clean}, and four out-of-distribution (OOD) conditions:
\textit{(1) random object displacement},
\textit{(2) distractors},
\textit{(3) unseen tablecloths}, and
\textit{(4) varying illumination}.
Each task is evaluated with 10 trials per condition, resulting in 250 trials per method.

\noindent\textbf{Results and Analysis.}
Fig.~\ref{fig:realworld} illustrates the comparison with $\pi_{0.5}$, Fast-WAM, HumanWAM, and Flex-$\pi$. The results place WRP at 55.6\% overall success, with the highest score on four of five tasks. These results suggest that direct prediction of future semantic,
spatiotemporal, and geometric representations supports generalizable robot manipulation without relying on pixel reconstruction.

\begin{figure}[t]
    \centering
    \includegraphics[width=\columnwidth]{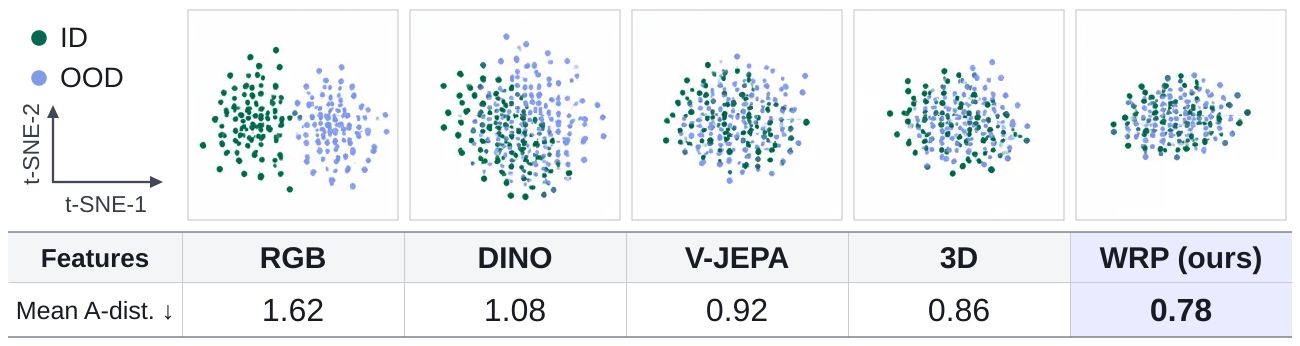}
\caption{\textbf{Representation invariance under distribution shifts.}
t-SNE projections visualize the feature distributions of ID (green) and OOD (blue) samples across different representations. Lower mean proxy $\mathcal{A}$-distance indicates lower domain separability.}
    \label{fig:representation_invariance}

\end{figure}

We further examine the robustness of different future prediction targets to distribution shifts across five real-world manipulation tasks. Figure~\ref{fig:representation_invariance} presents t-SNE projections alongside the mean proxy $\mathcal{A}$-distance~\cite{bendavid2010domains}. The t-SNE projections reveal distinct ID and OOD clusters for RGB latents, whereas non-RGB representations exhibit substantially greater overlap. This trend is consistent with the quantitative results, with the proxy $\mathcal{A}$-distance decreasing from 1.62 for RGB to 1.08 for DINO, 0.92 for V-JEPA, and 0.86 for 3D. WRP achieves the lowest distance of 0.78, representing a 51.9\% reduction relative to RGB. These results demonstrate that WRP learns more domain-invariant representations, providing evidence that jointly predicting semantic, spatiotemporal, and geometric features improves robustness to distribution shifts and supports policy generalization across environments.

\section{Conclusion}
\label{sec:conclusion}

Our study suggests that representation learning plays an important role in scaling world-action models, alongside data and model scale. A world model can learn underlying structure without explicitly reconstructing the visual future, and its predictive knowledge can extend beyond a particular embodiment. By reconsidering what to predict, we identify representation learning as a promising basis for extracting transferable knowledge from heterogeneous interactions. Furthermore, our findings suggest that learning world knowledge and utilizing it need not require the same level of complexity: rich representation supervision during pretraining can support simpler prediction at deployment. Together, these insights point toward a broader paradigm for robot learning, in which world modeling emphasizes the transferability and utility of predictive knowledge alongside the fidelity of generated futures.

\bibliographystyle{plainnat}
\bibliography{references}

\end{document}